\documentclass[10pt,twocolumn,letterpaper]{article}

\usepackage[pagenumbers]{cvpr}      %

\usepackage[T1]{fontenc}

\usepackage{listings}
\usepackage{tabularx}

\definecolor{cvprblue}{rgb}{0.21,0.49,0.74}
\usepackage[pagebackref,breaklinks,colorlinks,allcolors=cvprblue]{hyperref}
\usepackage{booktabs}   
\usepackage{etoc}
\usepackage{xcolor}
\newcommand{\gr}[1]{\textcolor{gray}{#1}}

\usepackage{xcolor}

\colorlet{sbcolor}{magenta!70!black}   %
\colorlet{jucolor}{green!60!black}     %

\newif\ifshowedits
\showeditsfalse      %

\ifshowedits

\else

\fi

\def\confName{CVPR}
\def\confYear{2027}

\title{NEON: Procedural Error Detection as Requirement Verification against Normal Executions}

\author{
Sebeen Jeong$^{*}$ \quad Jiu Won$^{*}$ \quad Chaewon Park \quad Kibeom Hong$^{\dagger}$\\
Sookmyung Women's University
}
\usepackage{multirow}
\begin{document}
\etocdepthtag.toc{mtmain}

\maketitle
{\let\thefootnote\relax\footnotetext{$^{*}$Equal contribution. \quad $^{\dagger}$Corresponding author.}}
\begin{abstract}
Procedural error detection localizes the errors a person makes while carrying out a procedure, and is typically learned from error-free videos only. Existing detectors use these normal videos as an appearance to match, a structure to check against, or a source of questions for a vision-language model (VLM), but not as a reference for how each condition is met. We present NEON, which verifies each requirement of a procedure against normal executions. It aligns a video to the task graph only to locate each requirement and ranks the observation there among the values of normal videos for the same requirement. Unassigned frames, step order, step durations, and VLM answers thus share one scale and yield a single score, whose threshold needs no error label. On four benchmarks, NEON achieves the highest frame-level AUC, improving the previous best by 9.0 points on EgoPER. Replacing this comparison with fixed rules lowers AUC on the same evidence, and the verification improves existing detectors without retraining.

\end{abstract}

\section{Introduction}
\label{sec:intro}
Procedural error detection aims to identify the errors that a person makes while carrying out a prescribed procedure, such as a recipe or an assembly manual, and to localize them in egocentric videos~\citep{EgoPED,CaptainCook4D,EgoOops}. It is a core capability for task assistants, since an unnoticed error can propagate to subsequent steps~\citep{HoloAssist,IndustReal,MistSense}. Following prior work~\citep{PIE-V,EgoPED,MistSense}, we distinguish two levels of deviation from a procedure.
At the sequence level, an action is inserted, or a step is skipped or performed out of order~\citep{Soran_2015_ICCV,PREGO,DTGL,GTG2Vid}.
At the execution level, the correct step is performed at the right point but with a wrong tool, object, or location~\citep{PIE-V,MistSense,GTG2Vid}. Since these errors are diverse and rare, collecting labeled examples of each is infeasible, and the task is commonly formulated as learning from error-free videos only~\citep{EgoPED,AMNAR,AEM,GTG2Vid}. Therefore, how normal videos are used largely determines what a detector can judge.

\begin{figure}[t]
  \centering
  \includegraphics[width=\linewidth]{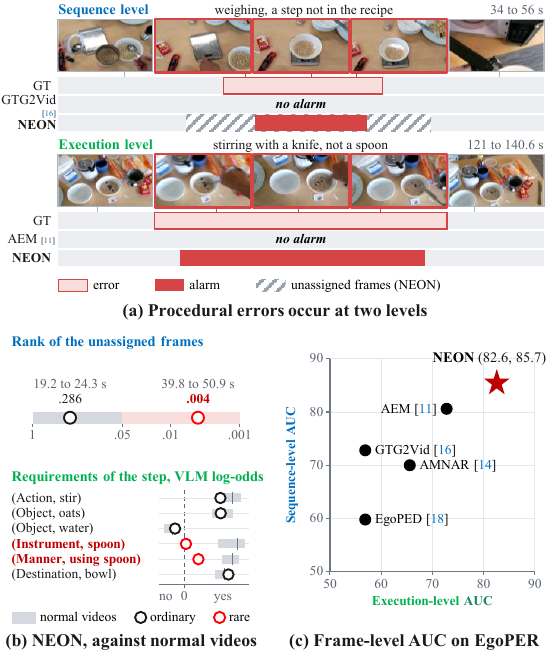}
  \vspace{-1em}
  \caption{\textbf{(a)} An inserted action and a wrong tool, missed by GTG2Vid and AEM, respectively, and flagged by NEON. \textbf{(b)} NEON ranks each observation among those of normal videos. Only the unassigned frames around the inserted action and the VLM answers about the spoon are rare. \textbf{(c)} Frame-level AUC on the errors of each level on EgoPER.}
  \label{fig:teaser}
  \vspace{-2em}
\end{figure}

Existing approaches differ in how they use normal videos. Appearance-based detectors~\citep{EgoPED,AMNAR,AEM} learn how correct executions look and score the deviation from this appearance, as in reconstruction-based video anomaly detection~\citep{MemAE,HF-VAD}. An execution error, however, often changes only one condition of a step, such as the tool, so the step still looks correct and the deviation stays small (Fig.~\ref{fig:teaser}(a)). Structure-based methods~\citep{PREGO,DTGL,GTG2Vid} instead recognize the steps with a model trained on normal videos and flag what the task graph does not permit. A step with a wrong tool thus passes once it is recognized, as does an inserted action that the alignment absorbs (Fig.~\ref{fig:teaser}(a)), while a frame is flagged whenever the alignment drops it~\citep{GTG2Vid}. VLM-based methods~\citep{ZeProM,AXG-Reasoner} query a VLM about each step, or the subactions within it, and take its answer as the decision. AXG-Reasoner builds its subaction graph from normal videos, but still cuts each answer at a fixed threshold, although the usual answer of a VLM differs across questions (Fig.~\ref{fig:teaser}(b)). Normal videos thus serve as an appearance to match, a structure to check against, or a source of questions, but not as a reference for how each condition of the procedure is met.

We address these limitations by verifying each requirement of a procedure against normal executions, rather than matching an execution as a whole to the appearance or the structure of normal videos. The requirements are the conditions implied by the procedure, such as the order of two steps or the tool of a step.  Normal executions serve as an answer key that records how each of them is met. In other words, normal videos are still used as a distribution, but over the values they show for a fixed requirement, such as the answers to the same question at the same step. This view has three consequences. First, a violated condition is judged by itself and is not diluted by the rest of a step that looks correct. Second, what normal executions also show, such as background frames between steps or the tendency of a VLM to answer affirmatively, is absorbed by the answer key instead of being taken as an error. Finally, every requirement is expressed as a rank among normal values, so heterogeneous evidence shares a common scale, and neither the answer key nor the threshold requires any error example.

To this end, we propose \textbf{NEON}, a framework that locates where each requirement applies and ranks the observation there among the values of normal executions for the same requirement (Fig.~\ref{fig:teaser}(a)). 
Unlike structure-based methods~\citep{DTGL,GTG2Vid}, NEON uses graph-based alignment to locate steps without treating the alignment result itself as an error. At the sequence level, it compares evidence from unassigned frames and changes in alignment cost with those observed in normal videos. At the execution level, it compares a frozen VLM's answers to step-specific questions and the duration of each step with their normal counterparts. The resulting ranks are combined into a frame-level error score, with a threshold determined solely from normal videos.

Experiments on four benchmarks, EgoPER~\citep{EgoPED}, CaptainCook4D~\citep{CaptainCook4D}, HoloAssist~\citep{HoloAssist}, and EgoOops~\citep{EgoOops}, show that NEON achieves the highest frame-level AUC on all of them, improving over the previous best method by 9.0 points on EgoPER (82.8 against 73.8). On EgoPER, it is also the best on both sequence-level and execution-level errors (Fig.~\ref{fig:teaser}(c)) and in segment-level F1. Replacing the comparison with normal executions by a fixed rule, such as flagging every unassigned frame or thresholding the raw VLM answer, lowers AUC on both EgoPER and CaptainCook4D with unchanged evidence. Ablations show that removing the unassigned-frame evidence, the order evidence, or the VLM lowers AUC most on added actions, ordering errors, and wrong tools or objects, respectively. Finally, the verification transfers to existing detectors without retraining, raising AEM from 73.8 to 80.2 on EgoPER, and NEON stays ahead of the previous best method with each of seven VLMs.

\section{Related work}
\label{sec:related}

\smallskip\noindent\textbf{Procedural error detection with normal videos.}
Procedural video benchmarks span assembly~\citep{EPIC-Tent,Assembly101}, industrial~\citep{IndustReal}, and everyday tasks~\citep{HoloAssist,EgoPED,CaptainCook4D,EgoOops}, covering both sequence-level and execution-level errors~\citep{IndustReal,EgoPED,CaptainCook4D,EgoOops,PIE-V}, as surveyed in~\citep{MistakeReview}. Some methods target step order and task dependencies~\citep{Ghoddoosian_2023_ICCV,PREGO,DTGL,DING2025104338}, and others target execution errors with a wrong tool, object, or action outcome~\citep{IndustReal,EgoPED,CaptainCook4D,AEM,MistSense,ESTANet}. Since examples of every possible error cannot be collected, many methods learn from normal videos only~\citep{EgoPED,PREGO,TI-PREGO,AMNAR,AEM,GTG2Vid,AXG-Reasoner}.

\smallskip\noindent\textbf{Appearance-based error detection.}
Appearance-based methods model how correct executions look and score the deviation from it. EgoPED~\citep{EgoPED} compares frames with step prototypes, AMNAR~\citep{AMNAR} compares segments with reconstructed representations of valid next actions, AEM~\citep{AEM} compares action prompts with segment representations enriched by object states and relations, and another work uses eye-gaze deviations~\citep{Gazing}. Even with object states and relations, cues are fused into one representation and judged by a single similarity or distance. A wrong tool or object can therefore be masked by an otherwise normal appearance, whereas NEON verifies each condition separately.

\smallskip\noindent\textbf{Structure-based error detection.}
Another line of work models step order and dependencies, learning task graphs or aligning videos to them~\citep{G2Vid,NEURIPS2023_d62e65cf}. Online methods check recognized steps against predicted next actions~\citep{PREGO,TI-PREGO}, task graphs, spatial-temporal beliefs, or procedure states~\citep{DTGL,DING2025104338,PROVIA}. GTG2Vid~\citep{GTG2Vid} aligns a video to a generalized task graph with background nodes and flags dropped frames. Its alignment alone decides, so a frame assigned to a step passes even with a wrong tool; NEON uses such an alignment only to locate each requirement and judges assigned and unassigned frames against normal videos.

\smallskip\noindent\textbf{VLM-based error detection.}
EgoTV~\citep{EgoTV} formulated task verification from language descriptions, and recent methods verify procedural steps with VLMs. AXG-Reasoner~\citep{AXG-Reasoner} splits action segments into subactions with a graph from normal videos and thresholds frozen-VLM correctness scores at 0.5, and ZeProM~\citep{ZeProM} segments and labels errors in a single VLM call without training videos. Others explain VLM decisions~\citep{storks-etal-2025-transparent} or attribute errors to violated semantic roles~\citep{MATT}. VLM answers, however, differ across questions~\citep{ConBench,DSG} even when the condition is met, so NEON judges each answer against normal answers to the same question.

\section{Method}
\label{sec:method_kb}

\subsection{Overview}
\label{sec:overview}
A procedure consists of $S$ steps, each described by an instruction, and a task graph $G=(\mathcal{V},\mathcal{E})$ whose nodes $\mathcal{V}=\{1,\dots,S\}$ are the steps and whose edge $(u,v)$ states that step $u$ must be completed before step $v$. We assume both are given, as in EgoPER and CaptainCook4D~\citep{EgoPED,CaptainCook4D}. For HoloAssist~\citep{HoloAssist}, which labels each step with a verb--noun pair, we use the pair as the instruction; when no task graph is provided, we build one from the training annotations or the instruction order. For each procedure, we also have a set $\mathcal{D}$ of normal videos, in which every step is performed correctly, with their step boundaries. Given a test video of $T$ frames without step boundaries, the goal is to assign each frame $t\in\{1,\dots,T\}$ a score $s_t$ that is high where the performer deviates from the procedure. No error examples are available, either for training or for choosing the decision threshold.

\begin{figure*}[t]
  \centering
  \includegraphics[width=0.9\textwidth]{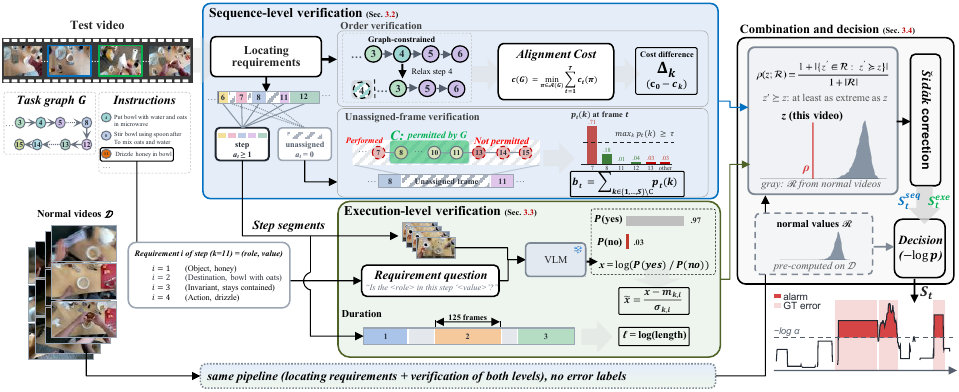}
    \vspace{-1em}
\caption{\textbf{Overview of NEON.} Observations at both levels are ranked against normal videos without error labels, and their ranks are combined into a frame score $S_t$.}
  \label{fig:method}
  \vspace{-1em}
\end{figure*}

A requirement is a condition that the procedure imposes on a correct execution, such as the order of two steps or the tool of a step. NEON verifies every requirement following the same two principles (Fig.~\ref{fig:method}). First, the requirement is observed at the place in the video where its violation would leave evidence. Second, the observation is judged against the same observation in normal videos. Accordingly, NEON aligns the video to the task graph, verifies sequence-level requirements on the order of the steps and on the frames assigned to no step (Sec.~\ref{sec:seq}), and verifies execution-level requirements inside each step (Sec.~\ref{sec:exec}). Each level yields a frame score, and the final score combines the two,
\begin{equation}
s_t=\Phi\left(s^{\mathrm{seq}}_t,\ s^{\mathrm{exe}}_t\right),
\label{eq:overview}
\end{equation}
where $\Phi$ is given in Sec.~\ref{sec:combine}. The only trained component is the temporal action segmentation network used for the alignment, and the VLM is queried without any training and only for the execution-level requirements.

\subsection{Sequence-level verification}
\label{sec:seq}

\smallskip\noindent\textbf{Locating requirements.}
Verifying a requirement first requires knowing where in the video it applies. Following the alignment framework of GTG2Vid~\citep{GTG2Vid}, we train a temporal action segmentation (TAS) network~\citep{DiffAct} on the normal videos and align each video to the task graph by dynamic programming, after repairing the graph using normal training videos. The TAS network predicts step and background probabilities for each frame $t$, with $p_t(k)$ for step $k$. Using these probabilities, the alignment finds the lowest-cost path permitted by $G$,
\begin{equation}
c(G)=\min_{\pi\in\mathcal{A}(G)}
\sum_{t=1}^{T}c_t(\pi),
\end{equation}
where $\pi$ is an alignment path, $\mathcal{A}(G)$ is the set of paths permitted by $G$, and $c_t(\pi)$ is the frame cost along $\pi$, determined by the TAS probabilities and the alignment state.

The resulting alignment assigns each frame $t$ a label
$a_t\in\{0,1,\ldots,S\}$. A maximal run of frames with
$a_t=k\geq1$ forms a step segment of step $k$, while
frames with $a_t=0$, including background and no-node
frames, are unassigned.
Because the path is chosen for the whole video at once,
a frame may be assigned to a step other than its most
probable class, or remain unassigned.

In the normal videos of EgoPER and CaptainCook4D,
24\% and 29\% of the frames are already unassigned,
so being unassigned is not evidence of an error by
itself, and no frame is flagged because of its label
alone. To keep normal and test videos comparable,
every video is aligned with a TAS network that has
not seen it.

Sequence-level deviations leave different traces in this alignment.
A step performed out of order cannot be placed where it occurs under the original graph constraints, but relaxing the constraints on that step can lower alignment cost.
An inserted action has no node in $G$. If it closely resembles a step, the alignment may place it in a segment of that step, where it is verified at the execution level (Sec.~\ref{sec:exec}). Otherwise its frames mostly remain unassigned. We therefore read ordering errors from the cost difference after relaxing the graph, and inserted actions from unassigned frames. A skipped step occupies no frame and cannot be expressed by a frame-level score, so we treat it in Supp.

\smallskip\noindent\textbf{Order verification.}
Since the alignment permits only orders allowed by $G$,
an ordering error cannot be read from its step segments.
For each step $k$, we instead relax only the ordering
constraints on $k$, keeping the order among the other
steps, and align the video again with minimum cost $c_k$.
A cost difference $\Delta_k=c_0-c_k$, where $c_0=c(G)$,
means that the video is explained much better when $k$ may break the order.

Cost differences also arise in normal videos and differ in
size across procedures, so we do not threshold $\Delta_k$.
We instead rank an observed value $z$ among the set $\mathcal{R}$ of values that normal videos produce for the same procedure,
\begin{equation}
\rho(z;\mathcal{R})=\frac{1+\left|\{z'\in\mathcal{R}\mid z'\succeq z\}\right|}{1+|\mathcal{R}|},
\label{eq:rank}
\end{equation}
where $z'\succeq z$ means that $z'$ is at least as extreme as $z$ in the direction that indicates an error, and a normal video's own values are removed from $\mathcal{R}$ when it is ranked. A small $\rho$ thus means that normal videos rarely produce such a value. We use this rank for all requirements in this paper.

For the order requirement, $\Delta_k$ is ranked among the cost differences of all steps in the normal videos, where a larger difference is more extreme.
Since an ordering error swaps two steps, the rank is attached to the frames of both: if $k$ was performed before a step $A$ that it must follow, the frames that the relaxed alignment moves to $k$ and the frames of $A$ receive it.
A frame marked by several steps keeps the smallest rank. Since a minimum looks rarer than a single rank, it is ranked once more against the per-segment minima of the normal videos, which gives the order rank $r^{\mathrm{ord}}_t$.

\smallskip\noindent\textbf{Unassigned-frame verification.}
Unassigned frames have no step identity, so no instruction can be checked on them, yet they hold inserted actions that the alignment places in no step. The procedure still imposes a requirement on them, since the task graph specifies which steps may occur at that point, and the probabilities $p_t(k)$ indicate which step a frame resembles. For an interval of unassigned frames preceded by a segment of step $L$ and followed by a segment of step $R$, let $\mathcal{C}$ be the set of steps that $G$ permits in between and that have not been performed yet, together with $L$ and $R$. We measure the probability assigned to steps outside this set,
\begin{equation}
b_t=\sum_{k\in\{1,\dots,S\}\setminus\mathcal{C}}p_t(k),
\label{eq:out}
\end{equation}

which excludes both the background and the steps permitted at that point. It thus stays low for the pauses and transitions that also occur in normal videos, and rises when a frame resembles a step not permitted there, including the repetition of a step already performed. This measurement presupposes that the network recognizes some step, so we consider only the frames whose largest step probability reaches a threshold $\tau$ set on normal videos, and the other unassigned frames carry no rank. How strongly the network confuses steps also differs across procedures, so $b_t$ is not thresholded directly. We obtain the unassigned-frame rank $r^{\mathrm{un}}_t=\rho(b_t;\mathcal{R}^{\mathrm{un}})$, where $\mathcal{R}^{\mathrm{un}}$ contains the values of $b_t$ in the unassigned frames that pass the same threshold in the normal videos of the same procedure, and a larger value is more extreme. An unassigned frame is thus flagged only when it shows a non-permitted step more strongly than the unassigned frames of normal videos do.

The smaller of the ranks available at a frame defines its sequence-level score $s^{\mathrm{seq}}_t$, with the correction given in Sec.~\ref{sec:combine}. The construction and repair of the task graphs, the alignment costs, the frame marking, the permitted set, and the threshold $\tau$ are given in Supp.

\subsection{Execution-level verification}
\label{sec:exec}
An execution error occurs inside a step segment. The performer carries out the right step at the right point of the procedure, but a condition of the instruction, such as the tool, the object, or the destination, is not met. The segment therefore still looks like its step, and a comparison of the whole segment with a step-level reference~\citep{EgoPED,AEM} is barely affected by such an error (Fig.~\ref{fig:teaser}(a)). The violated condition has to be examined by itself.

A VLM can examine a single condition, but its answer alone does not decide whether the condition is met. The VLM leans toward an affirmative answer even when it is given the question without the video, and how strongly it does so differs from one question to another (Sec.~\ref{sec:analysis}). A fixed threshold on the answer would then raise false alarms on questions that are usually answered with hesitation and miss errors on questions that are usually answered with confidence. We therefore rely on one assumption. In normal videos every requirement of a step is met, so the answers that normal videos give to a question show what a satisfied requirement looks like for that question.

\smallskip\noindent\textbf{Requirement questions.}
For each step, a frozen language model reads the instruction and lists the requirements that a correct execution must satisfy, each as a pair of a semantic role and a value, such as (Instrument, spoon) or (Destination, kettle). The roles come from a fixed schema adapted from PIE-V~\citep{PIE-V} and shared by all procedures and benchmarks, and each pair is turned into a yes-or-no question by a fixed template. For every step segment of every video, normal or test, a frozen VLM answers the question of each requirement $i$ of its step $k$ from 8 or 16 frames sampled from the segment, depending on its length. We record the answer $x$ as the log-odds of yes against no at the first output token.

\smallskip\noindent\textbf{Comparison with normal answers.}
Let $m_{k,i}$ and $\sigma_{k,i}$ be the median and spread of the answers that normal videos give to requirement $i$ of step $k$. We standardize each answer by them,
\begin{equation}
\tilde{x}=\frac{x-m_{k,i}}{\sigma_{k,i}},
\label{eq:req}
\end{equation}
so that $\tilde{x}$ expresses how far the answer departs from the usual answer to the same question, measured in the usual spread of that question. A single question is answered by too few normal videos to rank an answer within the question alone, whereas standardized answers are comparable across questions of a procedure. We therefore compute the requirement rank $r^{\mathrm{req}}=\rho(\tilde{x};\mathcal{R}^{\mathrm{req}})$, where $\mathcal{R}^{\mathrm{req}}$ contains the standardized answers of the normal videos of the same procedure and a smaller value is more extreme. A requirement is thus flagged only when the VLM is less affirmative than it usually is for the same question, by a margin that normal videos rarely show.

\smallskip\noindent\textbf{Duration.}
Some execution errors, such as slips and corrections, show less in any single condition than in how long the step takes. We apply the same comparison to the duration. The logarithm of the segment length is standardized by the median and spread of the normal segments of the same step, and its absolute value is ranked among those of the normal segments of the same procedure, since a step that is too short and one that is too long are both unusual. This gives the duration rank $r^{\mathrm{dur}}$.

All frames of a step segment share its ranks, and the smallest of them defines the execution-level score $s^{\mathrm{exe}}_t$, with the correction of Sec.~\ref{sec:combine}. The generation of the requirements, the question format, and the estimation of the spread are detailed in Supp.

\subsection{Combination and decision}
\label{sec:combine}
A frame carries a different number of ranks depending on where it lies. A frame in a step segment carries one rank for each requirement of the step and one for its duration, and may also carry an order rank, whereas an unassigned frame carries at most an unassigned-frame rank and an order rank. An error usually shows in only some of these ranks, so averaging them would dilute it, and we take the smallest instead. The smallest of many ranks, however, is small more often than the smallest of few, so frames with many requirements would raise more false alarms. We therefore correct the smallest rank of a set $A$ for its size,
\begin{equation}
\kappa(A) = 1-\left(1-\min A\right)^{|A|},
\label{eq:sidak}
\end{equation}

which is the \v{S}id\'{a}k~\cite{sidack} correction and is exact if the ranks are independent. The level scores are $s^{\mathrm{seq}}_t=\kappa(A^{\mathrm{seq}}_t)$ and $s^{\mathrm{exe}}_t=\kappa(A^{\mathrm{exe}}_t)$, where $A^{\mathrm{seq}}_t$ contains the order and unassigned-frame ranks available at frame $t$ and $A^{\mathrm{exe}}_t$ contains the requirement and duration ranks of its step segment. A small level score thus indicates a violation at that level.

The two levels are combined with the same correction. The result orders the frames, but a threshold on it has no fixed meaning, since the ranks are discrete and correlated. Following the second principle once more, we compare it with the corrected values of normal frames and define the final score as
\begin{equation}
s_t = -\log \rho\left(\kappa\left(\{s^{\mathrm{seq}}_t, s^{\mathrm{exe}}_t\}\right);\ \mathcal{R}^{\mathrm{frame}}\right),
\label{eq:final}
\end{equation}
which specifies $\Phi$ in Eq.~\eqref{eq:overview}. The set contains only the levels available at frame $t$, a smaller value is more extreme, and the negative logarithm makes $s_t$ large for a frame whose value is rare among normal frames. The reference set $\mathcal{R}^{\mathrm{frame}}$ contains the corrected values of all normal frames that carry at least one rank, each computed with its own video removed from every reference set. A frame is flagged when $s_t > -\log\alpha$, that is, when fewer than a fraction $\alpha$ of normal frames have a value as extreme, and we use $\alpha=0.05$. The threshold is thus set from normal videos alone, without any error label. A frame without any rank receives the lowest score $s_t=0$ and is never flagged.

Since each combination stage is determined by the smallest value in its set, every alarm can be traced to the rank that caused it. When this is a requirement rank, NEON reports its role-value pair as the requirement that deviates most from normal executions. The mapping of $s_t$ to the threshold grid of the evaluation protocol is given in Supp.

\section{Experiments}
\label{sec:exp}
\graphicspath{{./}{figs/}}

\begin{table*}[t]
\centering
\small
\setlength{\tabcolsep}{5pt}
\caption{Frame-level error detection (AUC and EDA, \%) under the protocol of AEM~\citep{AEM}. Numbers are those reported in the papers unless marked. $\dagger$ denotes a number measured by us with our evaluator. $\ddagger$ On EgoOops all methods are retrained under our protocol, and AMNAR does not finish on one task. \gr{\textit{All normal}} flags no frame and is excluded from the ranking. Bold and underline mark the best and the second best.}
\label{tab:main}
\begin{tabular*}{\textwidth}{@{\extracolsep{\fill}}l cc cc cc cc@{}}
\toprule
 & \multicolumn{2}{c}{EgoPER~\citep{EgoPED}} & \multicolumn{2}{c}{CaptainCook4D~\citep{CaptainCook4D}} & \multicolumn{2}{c}{HoloAssist~\citep{HoloAssist}} & \multicolumn{2}{c}{EgoOops$^\ddagger$~\citep{EgoOops}} \\
\cmidrule(lr){2-3}\cmidrule(lr){4-5}\cmidrule(lr){6-7}\cmidrule(lr){8-9}
Method & AUC & EDA & AUC & EDA & AUC & EDA & AUC & EDA \\
\midrule
\gr{\textit{All normal}} & \gr{50.0} & \gr{86.9} & \gr{50.0} & \gr{69.7} & \gr{50.0} & \gr{95.5} & \gr{50.0} & \gr{85.9} \\
\midrule
EgoPED~\cite{EgoPED} & 62.0 & 57.0 & 54.9 & 69.8 & 55.2 & 66.2 & 50.2 & \textbf{76.1} \\
AMNAR~\cite{AMNAR} & 68.5 & 64.4 & 60.2 & \textbf{72.3} & 56.5 & 69.9 & - & - \\
AEM~\cite{AEM} & 73.8 & \underline{66.7} & 62.5 & \underline{71.9} & 54.2$^\dagger$ & 67.3$^\dagger$ & 47.4 & 57.8 \\
\midrule
NEON (Qwen2.5-VL-7B) & \underline{80.5} & \textbf{75.1} & \underline{64.7} & 66.7 & \textbf{59.3} & \underline{83.1} & \underline{55.1} & 73.1 \\
NEON (Qwen3-VL-8B) & \textbf{82.8} & \textbf{75.1} & \textbf{65.1} & 66.8 & \underline{58.7} & \textbf{83.6} & \textbf{55.5} & \underline{73.8} \\
\bottomrule
\end{tabular*}
\vspace{-1em}
\end{table*}

\subsection{Experimental setup}
\label{sec:setup}

\smallskip\noindent\textbf{Datasets.}
The evaluation covers four benchmarks. EgoPER~\cite{EgoPED} contains five cooking tasks. We use its official test split and 146 of its 201 normal videos, since 55 normal training videos lack the VideoCLIP features released with GTG2Vid~\cite{GTG2Vid}. CaptainCook4D~\cite{CaptainCook4D} contains 24 recipes, and following AMNAR~\cite{AMNAR} its 164 normal recordings serve as normal videos and its 220 erroneous recordings as test videos. On HoloAssist~\cite{HoloAssist}, most training data contain errors, so we follow
AMNAR~\cite{AMNAR} and use the training videos with their erroneous segments removed as normal videos. EgoOops~\cite{EgoOops} has no established protocol for this setting, so every method is trained on 20 normal videos and tested on 30 erroneous videos of its five tasks. Apart from the error segments removed on HoloAssist~\cite{HoloAssist}, NEON uses no error label, and design choices made after inspecting test errors are listed in Supp.

\smallskip\noindent\textbf{Evaluation metrics.}
Methods that output a frame score are compared by frame-level AUC and EDA under the AEM~\cite{AEM} protocol with 41 thresholds, except on HoloAssist, where we use the official evaluator of AMNAR~\cite{AMNAR} and average its Verb and Noun settings. GTG2Vid~\cite{GTG2Vid} and AXG-Reasoner~\cite{AXG-Reasoner} output binary decisions only, for which AUC is undefined, so they are compared by their reported segment-level F1@.5. The binary decisions of NEON are taken at the single operating point $\alpha=0.05$ on all benchmarks. Statistical significance is assessed with a paired bootstrap, and a difference is called significant when its 95\% interval excludes zero.

\smallskip\noindent\textbf{Baselines and implementation details.}
The compared methods either use normal videos only~\cite{EgoPED,AMNAR,AEM,GTG2Vid} or query a VLM~\cite{AXG-Reasoner,ZeProM}. Following AEM~\citep{AEM}, we copy the numbers reported in each paper. A dagger marks a number measured by us with our evaluator, which is used where no number is reported and for paired comparisons. These numbers are close to the reported ones, such as 74.4 against 73.8 for the AUC of AEM on EgoPER. Methods that rely on ground-truth action boundaries or error labels are compared separately in Supp. NEON answers the requirement questions with Qwen3-VL-8B~\citep{Qwen3VL} by default, and results with Qwen2.5-VL-7B~\citep{Qwen25VL} are also reported. The TAS network and other implementation details are given in Supp.

\subsection{Quantitative results}
\label{sec:main}

\begin{table}[t]
\centering
\small
\caption{Segment-level error detection on EgoPER. N. and E. are the F1@.5 on normal and erroneous segments as defined by GTG2Vid~\citep{GTG2Vid}, and F1 is their mean. Each score is binarized at their default operating point, and NEON's at $\alpha=0.05$. AXG-Reasoner uses Qwen2.5-VL-32B~\citep{Qwen25VL}. Notation follows Tab.~\ref{tab:main}.}
\label{tab:segf1}
\begin{tabular*}{\columnwidth}{@{\extracolsep{\fill}}lccc@{}}
\toprule
Method & N. ($\uparrow$) & E. ($\uparrow$) & F1 ($\uparrow$) \\
\midrule
\gr{\textit{All normal}} & \gr{22.6} & \gr{0.0} & \gr{11.3} \\
\midrule
EgoPED~\cite{EgoPED} & 24.0 & 21.1 & 22.5 \\
AMNAR$^\dagger$~\cite{AMNAR} & 33.60 & 15.13 & 24.37 \\
AEM$^\dagger$~\cite{AEM} & 36.37 & 28.04 & 32.20 \\
\midrule
GTG2Vid~\cite{GTG2Vid} & \textbf{42.8} & 23.2 & 33.0 \\
AXG-Reasoner~\cite{AXG-Reasoner} & 36.4 & 30.4 & 33.4 \\
\midrule
NEON (Qwen2.5-VL-7B) & 38.97 & \underline{30.85} & \underline{34.91} \\
NEON (Qwen3-VL-8B) & \underline{39.95} & \textbf{32.39} & \textbf{36.17} \\
\bottomrule
\end{tabular*}
\vspace{-1em}
\end{table}

\smallskip\noindent\textbf{Frame-level detection.}
Tab.~\ref{tab:main} compares NEON with previous methods on the four benchmarks. NEON achieves the highest AUC on all of them with either VLM. With Qwen3-VL-8B, it improves over the strongest previous method by 9.0 points on EgoPER (82.8 against 73.8), 2.6 points on CaptainCook4D, 2.2 points on HoloAssist~\citep{HoloAssist}, and 5.3 points on EgoOops. On EgoPER it is the best on all five tasks and, compared with AEM, on all four error types, most clearly on modifications ($+11.88$). The gain over AEM is statistically significant on EgoPER, while the 95\% interval on CaptainCook4D includes zero. NEON also obtains the highest EDA on EgoPER (75.1 against 66.7) and HoloAssist (83.6 against 69.9). On CaptainCook4D and EgoOops, its EDA is below that of the best previous method. EDA, however, favors detectors that raise few alarms when most segments are normal, and a predictor that flags nothing obtains a higher EDA than every method on three benchmarks (gray row). On CaptainCook4D, NEON remains ahead of AEM in AUPRC (62.3 against 58.8) and step-level AUROC (64.7 against 59.2), and its lower EDA stems from alarms on the background segments adjacent to erroneous steps.

\smallskip\noindent\textbf{Segment-level detection.}
GTG2Vid and AXG-Reasoner output binary decisions, so we compare them using segment-level F1 (Tab.~\ref{tab:segf1}). On EgoPER, NEON reaches the highest F1 (36.2 against 33.0 and 33.4), with a VLM four times smaller than that of AXG-Reasoner. The gain comes from erroneous segments (32.4 against 23.2 and 30.4), whereas GTG2Vid is the best on normal segments. Under our evaluator, the gain is significant over AEM ($+3.97$) and marginally significant over GTG2Vid ($+3.35$, $p{=}.048$/.055 by seed). On CaptainCook4D, NEON ranks error frames better than AEM (Tab.~\ref{tab:main}), but its segment F1 is lower (9.9 against 21.5), even with matched alarm rate is raised to that of AEM (13.6 against 21.5).

\smallskip\noindent\textbf{Explanation.}
AXG-Reasoner~\citep{AXG-Reasoner} also reports an explanation metric, in which an LLM rates the similarity between an explanation and the ground-truth error description and an undetected error scores zero. Inserting the reported requirement into fixed templates, NEON obtains 36.5 over the 399 scored segments against 16.9 for AXG-Reasoner (17.4 reported), largely because it detects more errors, and 50.5 against 41.8 over the 114 segments that both methods detect and NEON explains (Fig.~\ref{fig:analysis}(b)). Since the metric also rewards repeating the step name, we read this as evidence that the requirement can serve as an explanation, not as a ranking of explanation quality.

\subsection{Qualitative results}
\label{sec:evidence}
\begin{figure}[t]
\centering
\includegraphics[width=\linewidth]{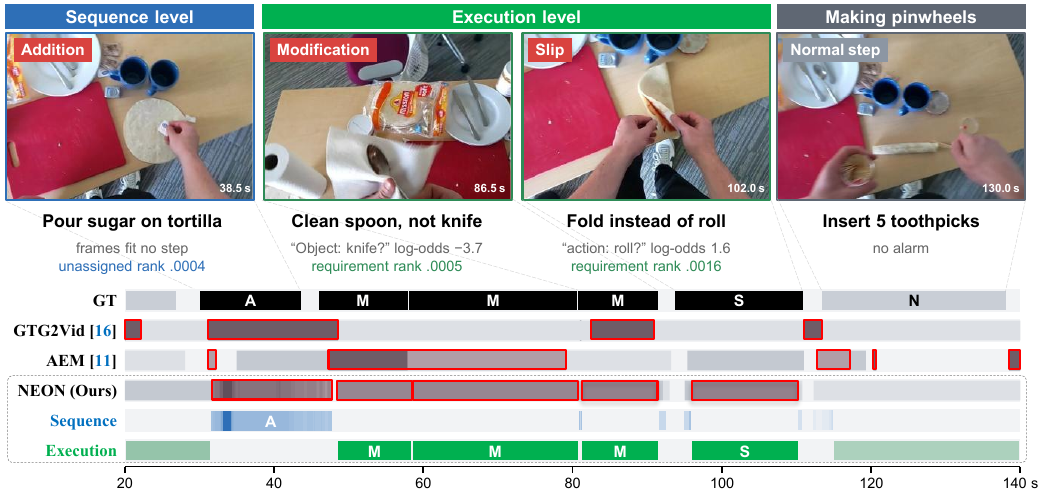}
\vspace{-1em}
\caption{\textbf{Evidence and alarms on one Pinwheels video of EgoPER.} Gray shows frame scores and red boxes mark alarms. GTG2Vid and AEM each miss three of the five error segments, while NEON covers all five. Best viewed zoomed in.}
\label{fig:qual_main}
\vspace{-1em}
\end{figure}

Fig.~\ref{fig:qual_main} shows part of one Pinwheels video of EgoPER with an addition, three modifications, and a slip. The addition fits no step, so its unassigned-frame rank is low (.0004). In the third modification and the slip, the VLM answer to one requirement falls below all 29 normal answers, giving requirement ranks of .0005 and .0016, although the answer for the slip (1.6) still favors yes on its own. GTG2Vid flags the addition and the third modification, AEM the first two modifications, and neither flags the slip. NEON flags at least 84\% of every error segment. The requirement behind each alarm, the knife or rolling, also serves as its explanation. Additional qualitative results are given in Supp.

\subsection{Ablation studies}
\label{sec:analysis}

\begin{table*}[t]
\centering
\small
\caption{\textbf{Analysis of NEON.} Frame-level AUC, with Qwen3-VL-8B in (a) and (b). (a) Starting from one level, the ranks of the other level are added one at a time, and the combination of Eq.~\ref{eq:sidak} is replaced. (b) The observations are kept, and the comparison with normal videos is replaced by a fixed rule. (c) The VLM that answers the requirement questions is replaced. Confidence intervals are given in the supplementary material.}
\vspace{-1em}
\label{tab:analysis}
\setlength{\tabcolsep}{3.5pt}
\begin{tabular}[t]{@{}lcc@{}}
\multicolumn{3}{c}{\textbf{(a) Components and combination}} \\
\toprule
Ranks & EgoPER & CC4D \\
\midrule
sequence level only & 55.09 & 61.03 \\
\quad + requirement rank & 79.60 & 65.15 \\
\quad + duration rank (NEON) & 82.83 & 65.09 \\
\midrule
execution level only & 70.07 & 57.59 \\
\quad + unassigned rank & 83.63 & 60.43 \\
\quad + order rank (NEON) & 82.83 & 65.09 \\
\midrule
\multicolumn{3}{@{}l}{\textit{Combination}} \\
mean of ranks & 79.12 & 60.87 \\
logistic (test labels) & 83.07 & 64.82 \\
\bottomrule
\end{tabular}\hfill
\begin{tabular}[t]{@{}lcc@{}}
\multicolumn{3}{c}{\textbf{(b) Fixed rules and normal comparison}} \\
\toprule
Decision & EgoPER & CC4D \\
\midrule
\multicolumn{3}{@{}l}{\textit{Unassigned frames}} \\
never flagged & 70.36 & 62.35 \\
all flagged & 72.78 & 52.70 \\
dropped frames flagged & 80.13 & 59.88 \\
vs.\ normal (NEON) & \textbf{82.83} & \textbf{65.09} \\
\midrule
\multicolumn{3}{@{}l}{\textit{VLM answers}} \\
one fixed cut & 78.52 & 63.57 \\
not standardized & 78.92 & 64.98 \\
vs.\ normal (NEON) & \textbf{82.83} & \textbf{65.09} \\
\midrule
\multicolumn{3}{@{}l}{\textit{Reference videos}} \\
other test videos & 70.98 & 63.93 \\
normal videos (NEON) & \textbf{82.83} & \textbf{65.09} \\
\bottomrule
\end{tabular}\hfill
\begin{tabular}[t]{@{}lcc@{}}
\multicolumn{3}{c}{\textbf{(c) VLM variants}} \\
\toprule
VLM & EgoPER & CC4D \\
\midrule
Gemma 4 E4B~\citep{Gemma4} & 75.90 & 63.93 \\
Qwen2.5-VL-7B~\citep{Qwen25VL} & 80.53 & 64.71 \\
InternVL3-8B~\citep{InternVL3} & 80.64 & 64.17 \\
InternVL3.5-8B~\citep{InternVL35} & 81.55 & 64.34 \\
Qwen2.5-VL-32B~\citep{Qwen25VL} & 82.37 & \underline{65.13} \\
Qwen3-VL-8B~\citep{Qwen3VL} & \underline{82.83} & 65.09 \\
GPT-4o~\citep{GPT4oSystemCard} & \textbf{83.63} & \textbf{65.68} \\
\midrule
CLIP similarity~\citep{CLIP} & 73.97 & 63.08 \\
w/o requirement rank & 74.23 & 62.87 \\
AEM~\citep{AEM} & 73.8 & 62.5 \\
\bottomrule
\end{tabular}
\vspace{-1em}
\end{table*}

\begin{figure*}[t]
\centering
\includegraphics[width=\textwidth]{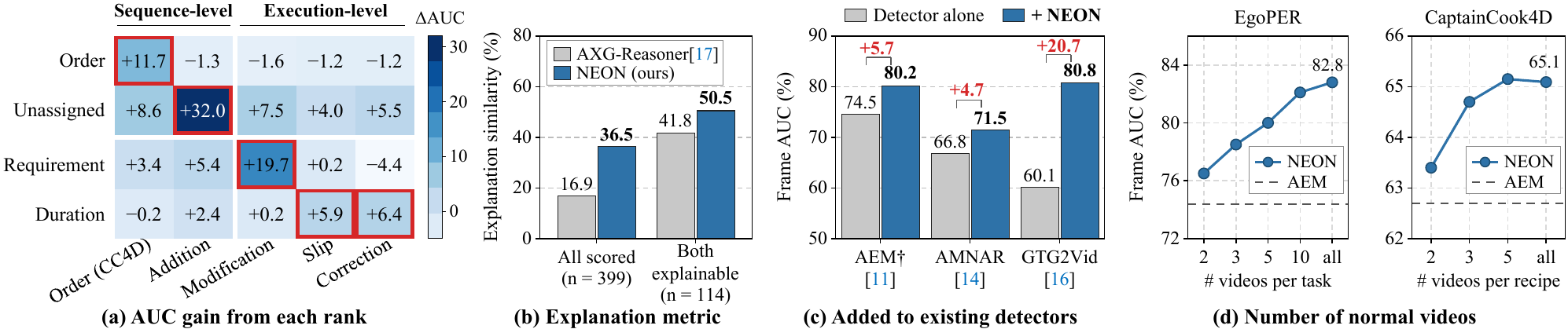}
\vspace{-2em}
\caption{(a) AUC gain from each rank per error type. Red boxes mark the types that violate the requirement each rank verifies. (b) Explanation metric of AXG-Reasoner on EgoPER. (c) Existing detectors on EgoPER with and without NEON, where $\dagger$ follows Tab. 1. (d) AUC against the number of normal videos.}

\label{fig:analysis}
\vspace{-1em}
\end{figure*}

\smallskip\noindent\textbf{Effect of each verification component.}
Starting from the sequence level, adding the execution level raises AUC from 55.1 to 82.8 on EgoPER and from 61.0 to 65.1 on CaptainCook4D, mostly through the requirement rank (Tab.~\ref{tab:analysis}(a)). In the other direction, AUC rises from 70.1 to 82.8 and from 57.6 to 65.1, mainly through the unassigned-frame rank on EgoPER and the order rank on CaptainCook4D. EgoPER contains no ordering error, so the order rank cannot help there and costs 0.8 points. Fig.~\ref{fig:analysis}(a) shows that each rank matters most for the errors that violate the requirement it verifies. Removing the unassigned-frame rank lowers AUC by 32.0 points on added actions, the requirement rank by 19.7 on modifications, and the order rank by 11.7 on the ordering errors of CaptainCook4D, while slips and corrections depend most on the duration rank. Averaging the ranks instead of taking the corrected minimum lowers AUC to 79.1 and 60.9, whereas a logistic combination trained with the test labels only matches it (83.1 and 64.8). One question per requirement rather than per step adds a small but consistent gain. Each rank thus serves its own requirement, and all benchmarks share one configuration.

\smallskip\noindent\textbf{Effect of the comparison with normal videos.}
Tab.~\ref{tab:analysis}(b) keeps all observations and replaces only the comparison with normal videos by a fixed rule. For unassigned frames, flagging all of them or only those dropped by the alignment lowers AUC on both benchmarks, and never flagging them equals removing the unassigned-frame rank. No fixed rule works because unassigned frames are no more likely to be erroneous than other frames (no more likely). For the VLM answers, cutting the raw answer at one value or ranking it without per-question standardization lowers AUC by 4.3 and 3.9 points on EgoPER. Without any video, Qwen3-VL-8B already gives the normal answer to 91.1\% of the EgoPER questions.

Building all reference sets from other test videos instead of normal videos lowers AUC from 82.8 to 71.0 on EgoPER, while the effects on CaptainCook4D are weaker and mostly not significant. The comparison also fixes the threshold without error labels, and 3.55\% of the frames of the normal test recordings of EgoPER are flagged at $\alpha=0.05$.

\subsection{Generality and robustness}
\label{sec:generality}

\smallskip\noindent\textbf{Applicability to existing detectors.}
To see whether the verification depends on our alignment, we attach its two levels to existing detectors without retraining them. The execution-level ranks are computed on the segments that the detector regards as steps and the unassigned-frame rank on the remaining frames, and both are combined with the rank of the detector score by Eq.~\ref{eq:sidak}. As shown in Fig.~\ref{fig:analysis}(c), overall AUC on EgoPER rises from 74.5 to 80.2 for AEM$^\dagger$, from 66.8 to 71.5 for AMNAR, and from 60.1 to 80.8 for our reproduction of GTG2Vid, and all gains are significant. The gains follow the correspondence found in the ablation. The execution level raises AUC on slips and modifications by 4.6 to 23.2 points, and the unassigned-frame rank raises it on added actions by 1.0 to 1.9 points.

\smallskip\noindent\textbf{Robustness to the VLM.}
We next examine whether the gain depends on a particular VLM by replacing the VLM that answers the requirement questions (Tab.~\ref{tab:analysis}(c)). NEON outperforms AEM with all seven VLMs on both benchmarks. A stronger VLM helps on EgoPER, where AUC ranges from 75.9 to 83.6, but hardly on CaptainCook4D, where it stays between 63.9 and 65.7. Many errors of CaptainCook4D concern measurement, timing, or temperature, which a short clip does not show regardless of the model. Replacing the VLM by the CLIP similarity between a segment and its step text removes the benefit of the requirement rank entirely (73.97 against 74.23 without the rank), so the gain requires a model that can read a condition.

\smallskip\noindent\textbf{Effect of the number of normal videos.}
Since every decision relies on normal videos, we measure how many of them are needed by rebuilding all reference sets from $K$ normal videos per procedure, with the TAS network kept fixed (Fig.~\ref{fig:analysis}(d)). Two videos are already sufficient to outperform AEM on both benchmarks (76.5 against 73.8 and 63.4 against 62.5), and AUC saturates at about ten videos on EgoPER and five on CaptainCook4D. The decision threshold needs slightly more data, since with two videos on CaptainCook4D it flags only 1.7\% of the error frames.

\raggedbottom
\section{Conclusion}
\label{sec:conclusion}
We revisited how normal videos are used in procedural error detection. Instead of matching an execution as a whole to their appearance or structure, NEON verifies each requirement of a procedure against the values that normal executions show for it. The alignment to the task graph only locates the requirements, and every observation is judged by its rank among normal values, which gives heterogeneous evidence one scale and a threshold that needs no error label. NEON achieves the highest frame-level AUC on four benchmarks, fixed rules in place of this comparison lower AUC on the same evidence, and the verification improves existing detectors without retraining. NEON verifies only conditions that are visible in a clip, so errors of degree, such as a quantity or a heating time, remain difficult, and its evidence is attached to whole segments, so alarms spread around segment boundaries. Evidence on degree can enter the same combination as a further rank, while sharper boundaries are left for future work.

\section*{LLM Usage Statement}
We used a large language model, namely Claude (Anthropic), as a writing and coding assistant. It was used to draft and revise text of the manuscript and supplementary material, to check grammar, spelling and consistency of terminology and notation, to adjust LaTeX formatting and cross-references, and to assist with code and the layout of figures. In addition, GPT-4o (OpenAI) is used as one of the vision-language models of NEON in the experiment on VLM variants (Tab.~\ref{tab:analysis}(c)). The research ideas, the method, the experiments and their results, and all scientific claims are the authors' own. The authors reviewed, edited and take full responsibility for all content.

{
    \small
    \bibliographystyle{ieeenat_fullname}
    \bibliography{main}
}

\end{document}